\documentclass[11pt]{article}

\usepackage[preprint]{acl}

\usepackage{times}
\usepackage{latexsym}

\usepackage[T1]{fontenc}
\usepackage[utf8]{inputenc}

\usepackage{microtype}

\usepackage{inconsolata}

\usepackage{graphicx}
\usepackage{amsmath}
\usepackage{enumitem}
\setitemize{itemsep=10pt,topsep=0pt,parsep=0pt,partopsep=0pt}
\usepackage{multirow} 
\usepackage{booktabs}
\usepackage[table]{xcolor}

\usepackage{tikz}
\usetikzlibrary{positioning,arrows.meta,fit,shapes.multipart}
\usepackage{subcaption}

\usepackage[most]{tcolorbox}

\usepackage{caption}

\usepackage{textcomp}   % 可选：一些文本符号更稳
\usepackage[ruled,vlined]{algorithm2e}
\usepackage{amssymb}

\usepackage{hyperref}
\usepackage{url}
\usepackage{booktabs}
\usepackage{tabularx}
\usepackage{amssymb}
\usepackage{pifont}
\usepackage{pifont}
\usepackage{multirow}
\usepackage{multirow}
\usepackage{graphicx}
\usepackage{booktabs}
\usepackage{caption}
\usepackage{amssymb}
\usepackage{tcolorbox}

\newcommand{\xmark}{\ding{55}}

\title{UConStance: From Utterance-Level to Evidence-Grounded User-Level Conversational Stance Detection}

\author{
\textbf{Yifan Xiang}\textsuperscript{1,2},
\textbf{Bin Liang}\textsuperscript{1,2}\thanks{Corresponding author.},
\textbf{Yuqi Huang}\textsuperscript{3},
\textbf{Ruifeng Xu}\textsuperscript{4},
\textbf{Kam-Fai Wong}\textsuperscript{1,2}
\\
\textsuperscript{1}The Chinese University of Hong Kong, Hong Kong, China \\
\textsuperscript{2}MoE Key Laboratory of High Confidence Software Technologies, China \\
\textsuperscript{3}The Hong Kong Polytechnic University, Hong Kong, China \\
\textsuperscript{4}Harbin Institute of Technology, Shenzhen, China \\
\texttt{\{yfxiang, kfwong, bliang\}@se.cuhk.edu.hk}
}

\begin{document}
\maketitle
\begin{abstract}
Conversational stance detection aims to interpret attitudes toward specific targets in discussions, yet understanding a user's overall stance requires identifying evidence across turns rather than in an isolated utterance. However, existing studies largely focus on utterance-level stance toward predefined topics or entities, leaving users' overall stances in the conversation and their evidence underexplored. To address this gap, we introduce \textbf{UConStance}, a user-level conversational stance detection benchmark containing 2,250 conversations, 204,803 utterances, 10,328 annotated users, and 19,648 evidence annotations. UConStance uses natural-language claims from social-media discussions as targets, annotates a user’s overall stance across the conversation, and grounds a stance in the user's own utterances. We evaluate seven large language models (LLMs) under multiple input settings to systematically evaluate their capabilities in user-level conversational stance detection and evidence grounding. We further propose \textbf{TRACE}, \textbf{T}ree-path \textbf{R}easoning with \textbf{A}nchored \textbf{C}onfidence \textbf{E}vidence, which constructs a user-centric information-relation tree, identifies evidence from its reasoning paths, and predicts stance by aggregating evidence-grounded paths. Experimental results show that TRACE consistently outperforms representative baselines, demonstrating the effectiveness of structured reasoning paths for user-level conversational stance detection. Data is available on \url{https://github.com/xyfyyds/UconStance}
\end{abstract}

\section{Introduction}

\begin{figure*}[t]
    \centering
    \includegraphics[width=\textwidth]{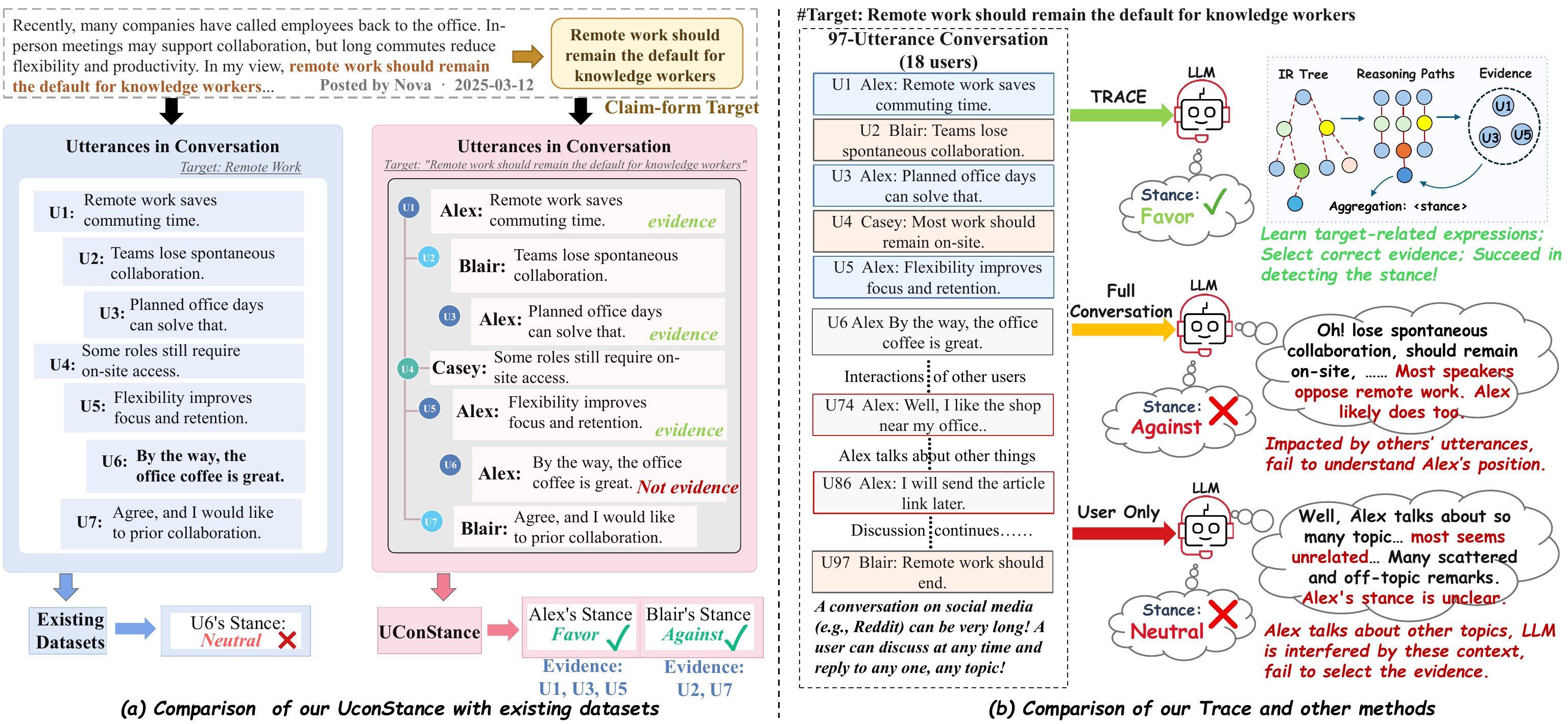}
    \caption{The left compares our UconStance with existing conversational stance detection datasets. The right shows the comparison between our method and other baselines.}
    \label{fig:introduction}
\end{figure*}

Stance detection aims to determine people’s attitude (e.g., Favor, Against, Neutral, or Irrelevant) towards a specific entity, topic, or claim \citep{augenstein2016stance}. Conversational stance detection extends this task by interpreting stance from conversations and interactions among participants \citep{niu-etal-2024-challenge}. Recently, social media has become an increasingly prominent platform for public discussion. Understanding where individuals stand is central to interpreting these discussions, while their positions are expressed, qualified, or revised across successive interactions. Therefore, learning a user's overall stance requires identifying supporting evidence from their own utterances, rather than relying on an isolated statement.

Existing research has advanced conversational stance detection by modelling conversational dependencies, speaker interactions, and target-aware information \citep{niu-etal-2024-challenge,barel-etal-2025-acquired,ding-etal-2025-zero}. Recent studies further exploit LLMs for knowledge augmentation, structured reasoning, and interpretation of complex conversational contexts \citep{zhang-etal-2024-llm-enabled,weinzierl-harabagiu-2024-tree,niu2026mt2}. Meanwhile, conversational stance detection benchmarks extend stance annotation to multi-party, multi-turn, and multilingual settings \citep{villa2020stance,10285715,niu-etal-2024-challenge,10.1145/3664647.3681416,10.1145/3701716.3715307,niu-etal-2026-cause,ding-etal-2025-zero}. However, these advances primarily improve the contextual interpretation of individual utterances, which do not necessarily establish their author's overall stance, and leave evidence identification insufficiently studied.

As illustrated in Figure~\ref{fig:introduction}(a), three fundamental limitations remain. \textbf{First, utterance-level annotation remains the predominant task formulation.} Existing studies typically assign stance labels to individual utterances \citep{10285715,10.1145/3664647.3681416,10.1145/3701716.3715307}, nevertheless, interpreting an utterance is not equivalent to determining its author's overall stance in the discussion. \textbf{Second, user-grounded evidence is underexplored}. Although recent work seeks to associate contextual causes with individual utterances \citep{niu-etal-2026-cause}, it does not explicitly ground a user's overall stance in their own utterances, which is necessary to distinguish the user's stance from the surrounding discussion. \textbf{Third, target spaces are often narrowly defined}. Many benchmarks focus on predefined entities or topics, such as political figures and organizations \citep{niu-etal-2024-challenge,10.1145/3701716.3715307}, whereas real-world discussions concern diverse proposition-level claims.

To address these limitations, we introduce \textbf{UConStance}, a user-level conversational stance detection benchmark that annotates a user's overall stance across the conversation, grounds the stance in utterances authored by the user, and adopts real-world claims discussed on Reddit's ChangeMyView \footnote{\url{https://www.reddit.com/r/changemyview/}} as proposition-level targets. UConStance contains 2,250 conversations, 204,803 utterances, 10,328 annotated users, and 19,648 evidence annotations. Subsequently, we systematically evaluate seven LLMs under six input settings to examine their capabilities in stance detection and evidence identification. The results reveal complementary roles of evidence and conversational context. Providing gold evidence substantially improves stance detection, whereas access to the complete conversation enables models to identify supporting evidence more effectively. Restricting the input to the user's own utterances sometimes yields better stance detection than using the complete conversation, suggesting that conversational context contains both useful interactions and potentially misleading information. Quantitatively, providing gold evidence improves average stance Macro-F1 by 7.62\%, while using the complete conversation improves evidence F1 by 2.83\%.

Building on these insights, we propose \textbf{TRACE}, \textbf{T}ree-path \textbf{R}easoning with \textbf{A}nchored \textbf{C}onfidence \textbf{E}vidence, an evidence-first framework that identifies stance-related evidence from the conversation before predicting the user's overall stance, as illustrated in Figure~\ref{fig:introduction} (b). To capture relations between a user's expressions across the conversation, TRACE constructs a user-centric information-relation tree that organizes target-related information from the user's utterances through semantic relations, with surrounding replies providing context for interpretation. The tree enables reasoning over chronological paths to identify evidence supported by confident and stance-consistent paths. TRACE maps evidence back to the corresponding user utterances and predicts the user's overall stance through aggregation of the paths grounded in these utterances. This design first identifies supporting evidence from the conversation, then uses evidence-bearing utterances to retain and weight reasoning paths for overall stance prediction, preserving relations across the user's expressions while limiting interference from unrelated exchanges. Experimental results show that TRACE improves average stance Macro-F1 by 8.18\% and 4.23\% over full-conversation and user-only inputs, respectively, and outperforms all baselines in evidence identification.

Our main contributions are as follows:

\begin{itemize}
    \item We introduce \textbf{UConStance}, a user-level conversational stance detection benchmark containing 2,250 conversations, 204,803 utterances, 10,328 annotated users, and 19,648 evidence annotations. UConStance labels users' overall stance, grounds the stance in users' own utterances, and adopts proposition-level claims as targets.

    \item We conduct a comprehensive evaluation of seven LLMs under multiple input settings, assessing both user-level stance detection and evidence identification. Our experiments reveal that gold evidence substantially improves stance detection, whereas the full conversation facilitates evidence identification but may mislead stance detection.

    \item We propose \textbf{TRACE}, an evidence-first framework that constructs a user-centric information-relation tree to identify stance-related evidence through path reasoning, then uses the corresponding user utterances to retain and weight reasoning paths for overall stance prediction. Experimental results demonstrate the effectiveness of evidence-first tree-path reasoning for user-level conversational stance detection.
\end{itemize}
\section{Related Works}

\subsection{Stance Detection Datasets}
Early stance detection datasets generally annotate the stance expressed by an individual text toward a given target. SemEval-2016 \citep{mohammad-etal-2016-semeval} established a benchmark based on tweets and several predefined targets, followed by domain-specific resources such as P-STANCE and COVID-19-Stance \citep{li-etal-2021-p,glandt-etal-2021-stance}. VAST~\citep{allaway-mckeown-2020-zero}, C-STANCE \citep{zhao-etal-2023-c}, and Stanceosaurus \citep{zheng-etal-2022-stanceosaurus} extended stance detection to unseen targets and multilingual settings. Recently, conversational benchmarks have interaction context: SRQ~\citep{villa2020stance} models replies and quotes; CANT-CSD, ZS-CSD, MT-CSD, C-MTCSD, and MT$^{2}$-CSD \citep{10285715,ding-etal-2025-zero,niu-etal-2024-challenge,10.1145/3701716.3715307,niu2026mt2} further extend the task to multi-turn and multi-party conversations. Cause-CSD \citep{niu-etal-2026-cause} additionally annotates contextual causes supporting stance annotations. Nevertheless, these datasets assign stance to individual utterances, lack annotations of the user's own utterances as evidence, and many are centred on a small set of predefined entities.

\subsection{Stance Detection Methods}
Earlier stance detection methods focus on representation learning and knowledge integration \citep{augenstein-etal-2016-stance,allaway-etal-2021-adversarial,liu-etal-2021-enhancing,liang-etal-2022-jointcl}, while recent work introduces LLM-based reasoning and collaboration \citep{gatto-etal-2023-chain,zhang-etal-2024-llm-driven,lan2024stance,weinzierl-harabagiu-2024-tree}. Conversational approaches further exploit reply structures and speaker interactions \citep{10285715,10415673,niu-etal-2024-challenge,ding-etal-2025-zero}, as well as LLM-derived discourse relations and contextual knowledge \citep{niu2026mt2,MENG2026133651}. However, these approaches primarily predict utterance-level stance, leaving the grounding of a user's overall stance in their own utterances underexplored. We address this gap by identifying evidence before predicting overall stance.
\section{UConStance Benchmark}

\begin{table*}[!t]
\centering

\begin{minipage}[t]{0.31\textwidth}
\vspace{0pt}
\centering
\begingroup
\footnotesize
\setlength{\tabcolsep}{2.5pt}
\renewcommand{\arraystretch}{1.0}

\begin{tabular*}{\linewidth}{@{\extracolsep{\fill}}lr@{}}
\toprule
Statistic & Number \\
\midrule
Conversations        & 2,250   \\[3.1pt]
Utterances           & 204,803 \\[3.1pt]
User-level instances & 10,328  \\[3.1pt]
Evidence annotations & 19,648  \\[3.1pt]
Summaries            & 2,250   \\[3.1pt]
Explanations         & 10,306  \\
\bottomrule
\end{tabular*}
\endgroup

\caption{Statistics of UConStance.}
\label{tab:dataset_statistics}
\end{minipage}\hfill
\begin{minipage}[t]{0.65\textwidth}
\vspace{0pt}
\centering
\begingroup
\footnotesize
\setlength{\tabcolsep}{2.5pt}
\renewcommand{\arraystretch}{1.0}

\begin{tabular*}{\linewidth}{@{\extracolsep{\fill}}lcclcc@{}}
\toprule
Dataset & Unit & Target & Evidence & Expl. & Summ. \\
\midrule
SRQ       & Utt. & Defined & --               & \xmark & \xmark \\
CANT-CSD  & Utt. & Defined & --               & \xmark & \xmark \\
CTSDT     & Utt. & Defined & --               & \xmark & \xmark \\
MT-CSD    & Utt. & Defined & --               & \xmark & \xmark \\
ZS-CSD    & Utt. & Defined & --               & \xmark & \xmark \\
Cause-CSD & Utt. & Defined & Contextual cause & \textbf{\checkmark} & \xmark \\
\midrule
\textbf{UConStance}
& \textbf{User}
& \textbf{Open claim}
& \textbf{User utterances}
& \textbf{\checkmark}
& \textbf{\checkmark} \\
\bottomrule
\end{tabular*}
\endgroup

\caption{Comparison with CSD datasets. Utt.: utterance level.}
\label{tab:dataset_comparison}
\end{minipage}

\end{table*}

\noindent\textbf{Dataset Collection.}
We collect multi-party discussions from Reddit's ChangeMyView community,\footnote{\url{https://www.reddit.com/r/changemyview/}} where a user presents a claim and other participants respond through threaded discussions. Each conversation contains an initiating post, its reply structure, and the chronologically ordered utterances of all participants. Each ChangeMyView post introduces a distinct natural-language viewpoint. We normalize the initiating viewpoint into a self-contained canonical claim and use it as the target. This produces 2,250 conversations, each associated with a distinct open-ended claim.

\noindent\textbf{Data Processing.}
We anonymize users and messages with conversation-local identifiers while preserving these relations. For each selected user, we construct an unlabeled instance \(x_i=(t_i,C_i,u_i,M_i)\), where \(t_i\) is the target, \(C_i\) is the full conversation, \(u_i\) is the user, and \(M_i\) contains the utterances authored by \(u_i\). Its annotation is \(a_i=(y_i,E_i,r_i)\), where \(y_i\in\{\textit{favor},\textit{against},\textit{neutral},\textit{irrelevant}\}\) is the overall stance, \(E_i\subseteq M_i\) is the supporting evidence, and \(r_i\) is the corresponding explanation.

\noindent\textbf{Model-Assisted Pre-annotation.}
We employ GPT-4o-mini to produce preliminary structured annotations. Given the \(x_i\), the model predicts the user's overall stance and identifies evidence from the user's own utterances. It also generates a concise explanation and marks potential stance changes when the user's position differs across stages of the discussion. Prompts are in Table~\ref{tab:prompt_annotation_full_conversation_stance_evidence}-\ref{tab:prompt_annotation_stance_change_segments}.

\noindent\textbf{Human Post-annotation.}
Six NLP researchers conduct post-annotation. They verify the claim-format target, correct stance labels, and remove or add evidence. Ambiguous cases are discussed until consensus is reached. The average Cohen's Kappa score is 0.73, indicating substantial agreement among the annotators.

\noindent\textbf{Additional Annotations.}
We first provide a \textbf{Conversation Summary} for each conversation. GPT-4o-mini takes the full conversation as input and summarizes its main arguments and interaction process, thereby evaluating whether compressed conversations preserve sufficient information for stance detection. Then, we provide \textbf{Explanations}. Given the target, gold stance, and gold evidence utterances, GPT-4o-mini generates a concise explanation describing how the evidence supports the user's stance. Prompts are in Table ~\ref{tab:prompt_auxiliary_conversation_summary_generation}-\ref{tab:prompt_annotation_reference_explanation_generation}.

\noindent\textbf{Data Statistics.}
As summarized in Table~\ref{tab:dataset_statistics}, UConStance contains 2,250 conversations and 204,803 utterances. We annotate 10,328 users and 19,648 evidence utterances, with an average of 4.59 annotated users per conversation. The stance distribution consists of 2,451 \textit{favor} instances (23.73\%), 5,064 \textit{against} instances (49.03\%), 2,476 \textit{neutral} instances (23.97\%), and 337 \textit{irrelevant} instances (3.26\%). The relatively high proportion of \textit{against} instances is consistent with the nature of ChangeMyView, where participants are encouraged to challenge the initiating viewpoint.

\noindent\textbf{Comparison with Existing Datasets.}
Table~\ref{tab:dataset_comparison} compares UConStance with representative conversational stance detection benchmarks. Unlike prior datasets that mainly annotate individual utterances toward predefined targets, UConStance provides user-level stance labels, claim-format targets, evidence from users' own utterances, explanations, and summaries. Cause-CSD is the closest benchmark in evidence grounding, but it annotates at the utterance level and provides contextual cause annotations for individual utterances \citep{niu-etal-2026-cause}, whereas UConStance aggregates evidence from the user's utterances to explain the stance.
\section{Tree-path Reasoning with Anchored Confidence Evidence}

\subsection{Task Definition}

Let \(t\) denote the target, \(u\) denote the user, and \(C=(m_1,\ldots,m_n)\) denote a chronologically ordered conversation. Each utterance is represented as \(m_i=(d_i,a_i,x_i,p_i)\), where \(d_i\), \(a_i\), \(x_i\), and \(p_i\) denote its identifier, author, text, and replied-to utterance, respectively. The utterances authored by \(u\) are chronologically ordered as \(\mathcal{U}_u=(m^u_1,\ldots,m^u_L)\), where the position of \(m^u_\ell\) is defined as its layer \(\ell\). Given \((t,u,C)\), the task is to identify evidence \(\widehat{\mathcal{E}}_u\subseteq\mathcal{U}_u\) from the user's own utterances and subsequently predict the user's overall stance \(\widehat{y}_u\in \mathcal{Y}=\{\textit{favor},\textit{against},\textit{neutral},\textit{irrelevant}\}\).

\subsection{Information-Relation Tree Construction}

For each utterance \(m^u_\ell\), TRACE constructs a local context \(\mathcal{C}^u_\ell=(m^u_\ell,\operatorname{parent}(m^u_\ell),\operatorname{children}(m^u_\ell))\), containing the utterance itself, the utterance it replies to, and the replies it receives. Given the target and this context, an LLM extracts a set of target-related information items:
\begin{equation}
\mathcal{I}_\ell=\operatorname{LLM}_{\mathrm{info}}(t,\mathcal{C}^u_\ell)=\{z_{\ell,1},\ldots,z_{\ell,n_\ell}\}.
\end{equation}
The current utterance is the only source of the extracted information, while its parent and children are used only to clarify its meaning. Each extracted information item \(z_{\ell,j}\) forms a node \(v_{\ell,j}=(\ell,z_{\ell,j},m^u_\ell)\), which records its layer, textual information, and source utterance. The nodes extracted from layer \(\ell\) are represented as \(\mathcal{V}_\ell=\{v_{\ell,1},\ldots,v_{\ell,n_\ell}\}\). Combining all layers gives the complete node set \(\mathcal{V}_u=\bigcup_{\ell=1}^{L}\mathcal{V}_\ell\). Let \(\mathcal{L}_u=(\ell_1,\ldots,\ell_R)\) denote the chronological sequence of non-empty layers. TRACE sequentially establishes relations between each pair of adjacent non-empty layers \((\ell_r,\ell_{r+1})\). For every node pair, LLM determines how the later relates to the earlier:
\begin{equation}
\begin{aligned}
r_{i,j}^{(r)}
&=\operatorname{LLM}_{\mathrm{rel}}(t,v_{\ell_{r+1},j},v_{\ell_r,i}),\\
\mathcal{A}_u
&=\left\{(v_{\ell_r,i},r_{i,j}^{(r)},v_{\ell_{r+1},j})\mid r_{i,j}^{(r)}\neq\varnothing\right\}.
\end{aligned}
\end{equation}
The resulting information-relation tree is \(\mathcal{T}_u=(\mathcal{V}_u,\mathcal{A}_u)\), representing how the user's target-related information evolves across successive utterances. Prompts are in Table~\ref{tab:prompt_trace_tree_information_extraction}--\ref{tab:prompt_trace_tree_adjacent_layer_relations}.

\subsection{Tree-Path Evidence Identification}

TRACE decomposes \(\mathcal{T}_u\) into chronological reasoning paths \(\mathcal{P}_u=\{P_1,\ldots,P_Q\}\). Isolated nodes are treated as single-node paths. For each path \(P_q\), LLM produces a stance distribution (Prompts are in Table~\ref{tab:prompt_trace_reasoning_path_stance_distribution}) \(p_q(y)=\operatorname{LLM}(y\mid t,P_q)\) over \(y\in\mathcal{Y}\), and \(\widehat{y}_q=\arg\max_{y\in\mathcal{Y}}p_q(y)\). We define its maximum label probability \(p_q^{\max}=p_q(\widehat{y}_q)\), the top-two probability margin as \(\Delta_q=p_q(\widehat{y}_q)-\max_{y\in\mathcal{Y},\,y\neq\widehat{y}_q}p_q(y)\), and the normalized predictive entropy as \(\widetilde{H}_q=-\sum_{y\in\mathcal{Y}}p_q(y)\log p_q(y)/\log|\mathcal{Y}|\). The path confidence is then computed as:
\begin{equation}
c_q=\log p_q^{\max}+\Delta_q-\widetilde{H}_q.
\end{equation}
Confidence is higher when the LLM assigns a high probability to one label, clearly separates it from the alternatives, and produces a low-uncertainty prediction. TRACE retains reliable non-irrelevant paths \(\mathcal{P}_u^{+}=\{P_q\in\mathcal{P}_u\mid\widehat{y}_q\neq\textit{irrelevant},\,c_q\geq\tau_p\}\). If no path reaches the threshold, the most confident non-irrelevant path is retained. If all paths are irrelevant, TRACE directly outputs \(\widehat{y}_u=\textit{irrelevant}\) and terminates the subsequent computation. Otherwise, their source utterances form \(\mathcal{E}_u^{(0)}=\operatorname{src}(\mathcal{P}_u^{+})\), while confidence-weighted voting gives \(\widehat{y}_u^{(0)}=\arg\max_{y\neq\textit{irrelevant}}\sum_{P_q\in\mathcal{P}_u^{+}}\bar{c}_q\mathbb{I}[\widehat{y}_q=y]\), where \(\bar{c}_q\) is the relative path confidence. For each candidate \(m\in\mathcal{E}_u^{(0)}\), let \(\mathcal{P}(m)\) be the retained paths containing \(m\). TRACE measures its support using path frequency, stance consistency, and maximum path confidence:
\begin{equation}
\begin{aligned}
f_{\mathrm{freq}}(m)
&=|\mathcal{P}(m)|,\\
f_{\mathrm{cons}}(m)
&=\frac{\sum_{P_q\in\mathcal{P}(m)}\mathbb{I}[\widehat{y}_q=\widehat{y}_u^{(0)}]}{|\mathcal{P}(m)|},\\
f_{\mathrm{conf}}(m)
&=\max_{P_q\in\mathcal{P}(m)}c_q.
\end{aligned}
\end{equation}
Each feature is independently min--max normalized within the candidate set as \(\widetilde{f}=(f-\min f)/(\max f-\min f)\), with identical values mapped to \(1\). Their mean defines the final support score \(s(m)=(\widetilde{f}_{\mathrm{freq}}(m)+\widetilde{f}_{\mathrm{cons}}(m)+\widetilde{f}_{\mathrm{conf}}(m))/3\). Candidates from the first \(K\) layers are treated as evidence anchors and retained directly. A later candidate is retained only if its support exceeds that of the strongest early anchor by \(\tau_e\):
\begin{equation}
\begin{aligned}
\widehat{\mathcal{E}}_u
&=\mathcal{E}_u^{A}\cup{}\\
&\left\{m\in\mathcal{E}_u^{(0)}\;\middle|\;
\begin{aligned}
&\ell(m)>K,\\
&s(m)>\max_{e\in\mathcal{E}_u^{A}}s(e)+\tau_e
\end{aligned}
\right\},
\end{aligned}
\end{equation}
where \(\mathcal{E}_u^{A}=\{m\in\mathcal{E}_u^{(0)}\mid\ell(m)\leq K\}\). This strategy establishes a stable, non-empty evidential core whenever stance-bearing paths are available, while admitting later utterances only when they provide incremental and path-consistent support, thereby balancing evidence sufficiency with resistance to redundancy and conversational noise.

\subsection{Evidence-Grounded Stance Prediction}

Eventually, TRACE retains the evidence-grounded paths \(\mathcal{P}_u^{E}=\{P_q\in\mathcal{P}_u^{+}\mid\operatorname{src}(P_q)\cap\widehat{\mathcal{E}}_u\neq\varnothing\}\). For each path, its evidence coverage \(\gamma_q\) is the proportion of its source utterances retained as final evidence. TRACE weights each path jointly by its relative confidence and evidence coverage, and obtains the overall stance through weighted aggregation:
\begin{equation}
\begin{aligned}
\gamma_q
&=\frac{|\operatorname{src}(P_q)\cap\widehat{\mathcal{E}}_u|}{|\operatorname{src}(P_q)|},\\
w_q
&=\bar{c}_q\gamma_q,\\
\widehat{y}_u
&=\operatorname*{arg\,max}_{\substack{y\in\mathcal{Y}\\y\neq\textit{irrelevant}}}
\sum_{P_q\in\mathcal{P}_u^{E}}w_q\,\mathbb{I}[\widehat{y}_q=y].
\end{aligned}
\end{equation}
Here, \(\bar{c}_q\) denotes the confidence of \(P_q\). Consequently, TRACE first identifies the evidence utterances and then derives the user's overall stance exclusively from paths grounded in that evidence.

\section{Experimentals}

\begin{table*}[!t]
\centering
\begingroup
\footnotesize
\setlength{\tabcolsep}{2.4pt}
\renewcommand{\arraystretch}{1.12}
\begin{tabular*}{\textwidth}{@{\extracolsep{\fill}}l*{14}{c}@{}}
\toprule
Model
& \multicolumn{5}{c}{Stance F1}
& \multicolumn{3}{c}{Evidence F1}
& \multicolumn{3}{c}{Exact Match}
& \multicolumn{3}{c}{Hit Any} \\
\cmidrule(lr){2-6}
\cmidrule(lr){7-9}
\cmidrule(lr){10-12}
\cmidrule(lr){13-15}
& FC & UO & GE+C & GEO & GE+S
& FC & UO & GS+C
& FC & UO & GS+C
& FC & UO & GS+C \\
\midrule
GPT-4o-mini
& 42.92 & 45.46 & \underline{46.03} & \textbf{49.65} & 36.08
& \textbf{67.27} & 63.65 & \underline{66.57}
& \textbf{24.45} & 23.17 & \underline{24.33}
& \underline{91.24} & \textbf{92.39} & 82.64 \\
GPT-4.1
& \underline{54.86} & 51.44 & \textbf{57.73} & 53.13 & 51.29
& \underline{64.18} & 62.09 & \textbf{67.84}
& 20.70 & \underline{22.87} & \textbf{24.94}
& \underline{93.72} & 91.88 & \textbf{96.15} \\
Claude Sonnet 4
& \textbf{50.20} & 44.25 & \underline{50.09} & 47.04 & 42.17
& \underline{62.50} & 61.02 & \textbf{63.04}
& \underline{21.62} & 21.50 & \textbf{23.06}
& \textbf{93.94} & 92.80 & \underline{93.49} \\
Qwen2.5-7B
& 27.74 & 33.80 & 33.81 & \textbf{45.65} & \underline{36.01}
& \textbf{61.48} & 57.32 & \underline{58.04}
& \textbf{22.89} & \underline{20.81} & 20.51
& \underline{74.20} & \textbf{95.13} & 68.12 \\
Qwen2.5-14B
& 43.94 & \underline{46.37} & 41.78 & \textbf{52.94} & 41.87
& \textbf{66.89} & 63.99 & \underline{66.60}
& \textbf{25.21} & 21.20 & \underline{24.40}
& \underline{92.68} & \textbf{94.97} & 85.18 \\
Qwen3-4B
& 34.32 & 33.04 & \underline{34.79} & \textbf{43.43} & 34.78
& \textbf{60.47} & \underline{58.22} & 48.63
& \textbf{21.71} & \underline{21.40} & 13.26
& \underline{80.31} & \textbf{93.34} & 50.45 \\
Qwen3-8B
& 32.71 & \underline{41.28} & 34.14 & \textbf{48.16} & 37.85
& \textbf{66.05} & 62.73 & \underline{64.96}
& \textbf{25.90} & 21.52 & \underline{24.39}
& \underline{78.70} & \textbf{95.75} & 72.78 \\
\bottomrule
\end{tabular*}
\endgroup
\caption{Results of seven models under six input settings. All values are percentages. FC, UO, GS+C, GEO, GE+C, and GE+S denote F\textit{ull Conversation}, \textit{User Only}, \textit{Gold Stance} + \textit{Conversation}, \textit{Gold Evidence Only}, \textit{Gold Evidence + Conversation}, and \textit{Gold Evidence + Summary}, respectively. The best and second-best results across input settings for each model and metric are shown in \textbf{bold} and \underline{underlined}, respectively.}
\label{tab:baseline_capability}
\end{table*}

\subsection{Experimental Settings}

\noindent\textbf{Models.} We evaluate four open-source models, Qwen2.5-7B-Instruct, Qwen2.5-14B-Instruct, Qwen3-4B-Instruct-2507, and Qwen3-8B, and three closed-source models, GPT-4o-mini, GPT-4.1, and Claude Sonnet 4. All models are evaluated on the complete UConStance benchmark. Baselines are evaluated with all seven models, while TRACE is evaluated with the open-source models because it requires candidate-label probabilities.

\noindent\textbf{Baseline Settings.} We consider six input settings. \textbf{\textit{Full Conversation}} jointly predicts stance and evidence from the target, user, and complete conversation. \textbf{\textit{User Only}} uses only the utterances authored by the user. \textbf{\textit{Gold Stance + Conversation}} provides the gold stance to evaluate evidence identification. For stance prediction, \textbf{\textit{Gold Evidence Only}}, \textbf{\textit{Gold Evidence + Conversation}}, and \textbf{\textit{Gold Evidence + Summary}} provide gold evidence with different amounts of conversational context. The gold-input settings serve as capability-oriented analyses rather than direct competitors to TRACE. We primarily compare TRACE with the non-oracle \textbf{\textit{Full Conversation}} and \textbf{\textit{User Only}} baselines, which do not receive gold stance or evidence.

\noindent\textbf{Implementation Details.} We use deterministic decoding with a temperature of \(0\). Information-relation trees are constructed using GPT-4o-mini, retaining up to three relevant child replies for each user utterance. For TRACE, we set \(K=3\), \(M=5\), \(N=64\), \(\tau_p=-0.8\), and \(\tau_e=0.5\). Prompts for baselines are in Table~\ref{tab:prompt_annotation_full_conversation_stance_evidence} and Tables~\ref{tab:prompt_baseline_user_only_stance_evidence}--\ref{tab:prompt_baseline_gold_evidence_conversation_summary_to_stance}.

\noindent\textbf{Evaluation Metrics.} Macro-F1 over the four labels is the primary metric for stance prediction. Evidence F1 is the primary metric for evidence identification, with Exact Match and Hit Any reported as supplementary metrics. Exact Match requires complete agreement between the predicted and gold evidence sets, whereas Hit Any requires at least one shared utterance. Instances without gold evidence are excluded from evidence evaluation but remain included in stance evaluation.

\begin{table*}[!t]
\centering
\begingroup
\footnotesize
\setlength{\tabcolsep}{2.5pt}
\renewcommand{\arraystretch}{1.0}

\begin{tabular*}{\textwidth}{@{\extracolsep{\fill}}l*{8}{c}@{}}
\toprule
& \multicolumn{4}{c}{Qwen2.5-7B}
& \multicolumn{4}{c}{Qwen2.5-14B} \\
\cmidrule(lr){2-5}
\cmidrule(lr){6-9}
Method
& Stance F1 & Evidence F1 & Exact Match & Hit Any
& Stance F1 & Evidence F1 & Exact Match & Hit Any \\
\midrule

Full Conversation
& 27.74 & \underline{61.48} & \underline{22.89} & 74.20
& 43.94 & \underline{66.89} & \underline{25.21} & 92.68 \\

User Only
& \underline{33.80} & 57.32 & 20.81 & \textbf{95.13}
& \underline{46.37} & 63.99 & 21.20 & \underline{94.97} \\

\textbf{TRACE}
& \textbf{41.96} & \textbf{71.64} & \textbf{25.77} & \underline{95.08}
& \textbf{46.50} & \textbf{71.78} & \textbf{25.91} & \textbf{95.15} \\

\midrule
& \multicolumn{4}{c}{Qwen3-4B}
& \multicolumn{4}{c}{Qwen3-8B} \\
\cmidrule(lr){2-5}
\cmidrule(lr){6-9}

Full Conversation
& \underline{34.32} & \underline{60.47} & \underline{21.71} & 80.31
& 32.71 & \underline{66.05} & \underline{25.90} & 78.70 \\

User Only
& 33.04 & 58.22 & 21.40 & \underline{93.34}
& \underline{41.28} & 62.73 & 21.52 & \textbf{95.75} \\

\textbf{TRACE}
& \textbf{40.77} & \textbf{72.00} & \textbf{25.93} & \textbf{95.56}
& \textbf{42.18} & \textbf{71.89} & \textbf{25.92} & \underline{95.34} \\

\bottomrule
\end{tabular*}
\endgroup
\caption{Comparison between TRACE and the input-matched baselines. All values are percentages. The best and second-best results for each model and metric are shown in \textbf{bold} and \underline{underlined}, respectively.}
\label{tab:trace_comparison}
\end{table*}

\subsection{LLM Capabilities under Different Input Settings}

Table~\ref{tab:baseline_capability} reports the results of the six baselines. For stance detection, Gold Evidence Only achieves the highest average Macro-F1 of 48.57, exceeding Full Conversation and User Only by 7.62\% and 6.34\%, respectively. Directly providing evidence removes unrelated content and allows models to focus on stance-bearing expressions, confirming that evidence identification is a major prerequisite for user-level stance detection. GPT-4.1 benefits from combining gold evidence with the full conversation, achieving the highest overall Macro-F1 of 57.73, whereas Qwen models perform better with gold evidence alone. Thus, surrounding interactions can clarify how an utterance responds to the discussion, but may also introduce arguments from other users that distract stance prediction. Gold Evidence + Conversation Summary performs consistently below Gold Evidence Only and other baselines, suggesting that conversation-level compression weakens speaker-specific relations between the evidence and the target. Similarly, User Only improves the average Macro-F1 over Full Conversation by 1.28\%, but reduces performance for some models. This suggests that utterances from other participants provide important context for interpreting the target user's replies and rebuttals, while also introducing potentially misleading information.

For evidence identification, Full Conversation achieves an average F1 of 64.12, outperforming User Only by 2.83\%. Although evidence is restricted to the target user's utterances, surrounding interactions provide context for interpreting them. Providing the gold stance also fails to consistently improve evidence extraction, indicating that knowing the overall position does not directly reveal where that position is expressed. Overall, the results highlight complementary roles for evidence and context: reliable evidence substantially facilitates stance detection, whereas conversational context supports the identification and interpretation of stance-relevant evidence.

\subsection{TRACE Results}

We compare TRACE with Full Conversation and User Only because none of these settings receives gold stance or gold evidence, making them input-matched baselines for our method. As shown in Table~\ref{tab:trace_comparison}, TRACE achieves the highest stance Macro-F1 and evidence F1 for each of the four models. Averaged across these models, TRACE improves stance Macro-F1 over Full Conversation and User Only by 8.18\% and 4.23\%, respectively, while improving evidence F1 by 8.11\% and 11.26\%. It also improves Exact Match by 1.96\% and 4.65\% over the two baselines. The joint gains in stance Macro-F1, evidence F1, and Exact Match indicate that TRACE identifies a more complete and precise evidence set and uses the selected evidence effectively for stance detection. These results demonstrate the benefit of structuring conversational relations before evidence identification: compared with Full Conversation, TRACE mitigates interference from irrelevant content, while compared with User Only, it preserves the contextual interactions required to interpret the user's expressions. TRACE further enables open-source models to achieve performance competitive with strong closed-source models. Qwen2.5-14B with TRACE reaches stance Macro-F1 of 46.50, exceeding the best non-oracle GPT-4o-mini result by 1.04\%. TRACE achieves an average evidence F1 of 71.83, outperforming the closed-source models across all baselines by an average of 7.59\%. It also surpasses the best closed-source result of 67.84 by 3.99\%.

\begin{table*}[!t]
\centering

% Left: component ablation
\begin{minipage}[t]{0.65\textwidth}
\vspace{0pt}
\centering
\begingroup
\footnotesize
\setlength{\tabcolsep}{2pt}
\renewcommand{\arraystretch}{1.0}

\begin{tabular*}{\linewidth}{@{\extracolsep{\fill}}lcccc@{}}
\toprule
& \multicolumn{2}{c}{Qwen2.5}
& \multicolumn{2}{c}{Qwen3} \\
\cmidrule(lr){2-3}\cmidrule(l){4-5}
Method & 7B & 14B & 4B & 8B \\
\midrule
TRACE
& \textbf{41.96}/\textbf{71.64}
& \textbf{46.50}/\textbf{71.78}
& \textbf{40.77}/\textbf{72.00}
& \textbf{42.18}/\textbf{71.89} \\
w/o Relational Paths
& 28.90/46.91 & 28.34/46.77 & 30.61/49.06 & 30.61/47.72 \\
w/o Evidence Pruning
& \underline{41.30}/\underline{55.53}
& \underline{45.61}/\underline{55.64}
& \underline{40.50}/\underline{55.09}
& \underline{41.92}/\underline{55.41} \\
Random Selection ($k=5$)
& 37.16/-- & 28.06/-- & 29.03/-- & 30.67/-- \\
BM25 Selection ($k=5$)
& 37.98/-- & 37.22/-- & 29.57/-- & 31.40/-- \\
\bottomrule
\end{tabular*}
\endgroup

\caption{Component ablation results (\%). Each cell reports stance \mbox{Macro-F1} / evidence F1.}
\label{tab:component_ablation}
\end{minipage}\hfill
%
% Right: explanation generation
\begin{minipage}[t]{0.32\textwidth}
\vspace{0pt}
\centering
\begingroup
\footnotesize
\setlength{\tabcolsep}{1.5pt}
\renewcommand{\arraystretch}{1.0}

% Align the bottom rule with the five-row table on the left.
\def\exprow{\rule[-6.33pt]{0pt}{16.67pt}}

\begin{tabular*}{\linewidth}{@{\extracolsep{\fill}}lcccc@{}}
\toprule
& \multicolumn{2}{c}{Qwen2.5}
& \multicolumn{2}{c}{Qwen3} \\
\cmidrule(lr){2-3}\cmidrule(l){4-5}
Input Setting & 7B & 14B & 4B & 8B \\
\midrule
\exprow User Utterances
& 5.13 & 7.29 & 4.94 & 5.64 \\
\exprow Oracle Input
& \textbf{8.71}
& \textbf{9.05}
& \underline{6.07}
& \textbf{8.14} \\
\exprow TRACE
& \underline{8.13}
& \underline{8.43}
& \textbf{6.38}
& \underline{7.69} \\
\bottomrule
\end{tabular*}
\endgroup

\caption{Explanation generation results (BLEU, \%).}
\label{tab:explanation_results}
\end{minipage}

\end{table*}

\begin{figure*}[t]
    \centering
    \includegraphics[width=\textwidth]{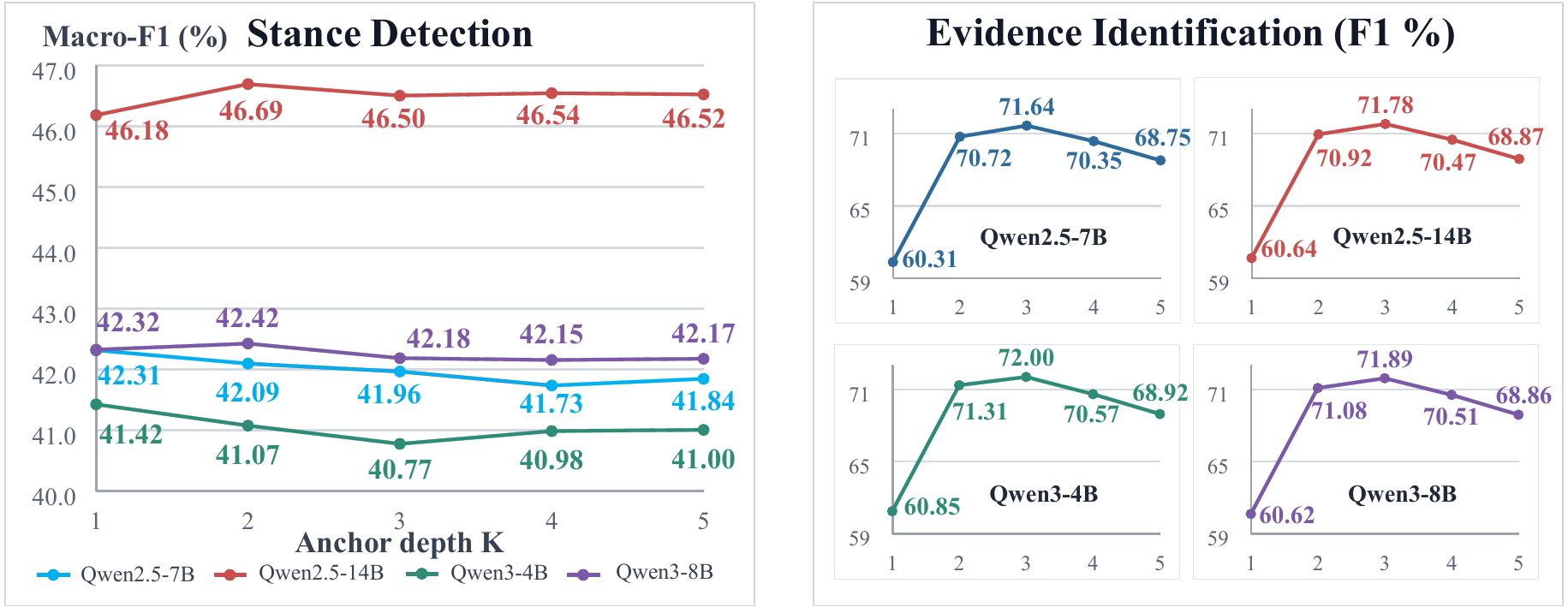}
    \caption{Sensitivity analysis of the anchor depth $K$ across four open-source models. The left panel reports stance Macro-F1, while the four subplots on the right report evidence F1 for each model.}
    \label{fig:k_sensitivity}
\end{figure*}

\subsection{Ablation Study}

We conduct component ablation and anchor-depth sensitivity experiments on the four open-source models. As shown in Table~\ref{tab:component_ablation}, \textit{w/o Relational Paths} replaces chronological reasoning paths with independently scored single-node paths, while \textit{w/o Evidence Pruning} retains all candidate evidence recovered from the selected paths. We further replace TRACE's evidence-selection mechanism with two direct selection strategies: \textit{Random Selection} randomly samples up to five utterances authored by the user, whereas \textit{BM25 Selection} retrieves up to five user utterances according to their lexical relevance to the target. The selected utterances are directly provided to the LLM for stance detection.

Removing relational paths reduces average stance Macro-F1 and evidence F1 by 13.24\% and 24.21\%, respectively, demonstrating that isolated information nodes are insufficient for modelling how the user's stance develops across multiple utterances. Removing evidence pruning decreases evidence F1 by 16.41\% but stance Macro-F1 by only 0.52\%, indicating that the constructed reasoning paths already capture informative stance signals, while support-anchored pruning primarily improves evidence quality. Replacing TRACE's evidence selection with BM25 or random selection reduces average stance Macro-F1 by 8.81\% and 11.62\%, respectively. This shows that merely selecting a fixed number of lexically relevant or randomly sampled utterances cannot recover the structured stance trajectory captured by TRACE.

We further vary the anchor depth \(K\) from 1 to 5. As shown in Figure~\ref{fig:k_sensitivity}, stance Macro-F1 remains nearly unchanged across different values of \(K\), demonstrating that TRACE is robust to the choice of anchor depth. This stability suggests that stance detection is supported by consistent evidence-grounded reasoning paths rather than dependent on a particular pruning boundary. Evidence F1 is more sensitive to \(K\) and reaches its best performance at \(K=3\), indicating a suitable balance between retaining informative utterances and filtering redundant content.

\subsection{Explanation Generation}

We evaluate whether the evidence-grounded reasoning paths produced by TRACE can support natural-language explanation generation. We compare three settings. \textit{User Utterances} directly generates an explanation from the target and all utterances authored by the user. \textit{Oracle Input} uses the gold stance label and evidence as generation conditions. TRACE generates the explanation from its evidence-grounded paths used for stance detection. Prompts are in Tables~\ref{tab:prompt_explanation_user_utterances_baseline}--\ref{tab:prompt_explanation_trace_evidence_grounded_paths}. We use BLEU as the evaluation metric. As shown in Table~\ref{tab:explanation_results}, TRACE consistently outperforms direct generation from all user utterances, improving average BLEU from 5.75 to 7.66. It also remains competitive with oracle-input generation, which obtains an average BLEU of 7.99, with a maximum difference of only 0.62 and the best performance on Qwen3-4B. These results demonstrate that the evidence identified by TRACE captures the information required to explain the stance, and the reasoning paths provide an effective intermediate representation for evidence-grounded explanation.

\section{Conclusion}

In this work, we introduce \textbf{UConStance}, a user-level conversational stance detection benchmark featuring open-ended claim targets, overall user-level stance annotations, and user-grounded evidence annotations. Extensive experiments on seven LLMs under multiple input settings show that reliable evidence substantially improves stance detection, whereas conversational context facilitates evidence identification but can also mislead the user's position.  We further propose \textbf{TRACE}, an evidence-first framework that constructs a user-centric information-relation tree to identify supporting evidence through path reasoning and predicts overall stance by aggregating paths grounded in the selected user utterances. Experimental results demonstrate that TRACE consistently improves user-level conversational stance detection and evidence grounding over strong baselines.

\section*{Limitations}
There are several limitations in this work. First, TRACE is evaluated on four open-source models, and further validation on larger models and other model families would help assess its broader applicability. Second, tree construction and path scoring add computational overhead compared to the User Only baseline, while the constructed trees can be reused across models. Third, UConStance is derived from Reddit's ChangeMyView community and reflects the discussion patterns and stance distribution of this setting. Generalization to other platforms and languages remains to be evaluated.

\section*{Ethical Considerations}
This research focuses on conversational stance detection using discussions from Reddit's ChangeMyView community. We replace user and message identifiers with conversation-local identifiers. Human annotators verified the stance and evidence annotations and were compensated at \$20 per hour. The proposed dataset is MIT-licensed and for research purposes. The conversations may contain controversial or sensitive opinions, and our method may produce incorrect predictions. The dataset content and model outputs do not represent the views of the authors.
% \section*{Acknowledgments}


\bibliography{custom}

\appendix

\section{Prompts}
\label{sec:appendix_prompts}

This appendix presents the prompts used for benchmark construction, baseline evaluation, TRACE, and the supplementary explanation-generation experiment. Placeholder variables enclosed in braces are replaced with instance-specific inputs at inference time. Prompts that implement the same operation in benchmark construction and evaluation are reported once.

Tables~\ref{tab:prompt_annotation_full_conversation_stance_evidence}--\ref{tab:prompt_annotation_reference_explanation_generation} report the prompts used for benchmark construction and auxiliary annotations, including stance and evidence annotation, stance-change segmentation, conversation summarization, and reference-explanation generation. Tables~\ref{tab:prompt_baseline_user_only_stance_evidence}--\ref{tab:prompt_baseline_gold_evidence_conversation_summary_to_stance} provide the prompts for the different baseline input settings, while Table~\ref{tab:prompt_annotation_full_conversation_stance_evidence} is also reused for the Full Conversation baseline. Tables~\ref{tab:prompt_trace_tree_information_extraction}--\ref{tab:prompt_trace_reasoning_path_stance_distribution} describe the prompts used by TRACE for information extraction, relation identification, and path-level stance detection. Finally, Tables~\ref{tab:prompt_explanation_user_utterances_baseline}--\ref{tab:prompt_explanation_trace_evidence_grounded_paths} present the prompts used in the supplementary explanation-generation experiments.

\section{Qualitative Case Studies}
\label{app:case_studies}

We examine two representative cases from Qwen2.5-7B in which both input-matched baselines produce incorrect stance labels, whereas TRACE predicts the correct stance and exactly recovers the gold evidence.

\noindent\textbf{Case 1: Distinguishing a qualification from an overall stance.}
The first case (\texttt{p008232}, \texttt{p008232\_user1}) concerns whether employers should be prohibited from making employment decisions based on factors unrelated to job performance. The gold stance is \textit{favor}, while both Full Conversation and User Only predict \textit{against}. The user initially argues that employment decisions should not depend on unrelated personal characteristics, subsequently acknowledges that trustworthiness or a criminal record may be relevant to particular occupations, and finally reiterates that private behavior unrelated to work should not affect employment. The baselines overemphasize the intermediate qualification and interpret it as opposition to the target. TRACE instead represents the qualification as a development of the user's initial principle and connects the final statement to its reaffirmation. It consequently predicts \textit{favor} and exactly recovers the three gold evidence utterances.

\noindent\textbf{Case 2: Recovering a balanced stance from mixed expressions.}
The second case (\texttt{p010340}, \texttt{p010340\_user\_unknown}) concerns whether cultural appropriation is inherently wrong or harmful. The gold stance is \textit{neutral}, whereas Full Conversation and User Only both predict \textit{against}. The user distinguishes subjective offense from actual harm, acknowledges that some symbolic practices may be perceived as disrespectful, and questions whether such offense is sufficient to establish moral wrongdoing. Directly aggregating these utterances causes the baselines to treat the negative expressions as a clear opposing stance. TRACE organizes them as related qualifications along the user's reasoning trajectory and therefore identifies the overall stance as \textit{neutral}. It also exactly recovers the three annotated evidence utterances. Together, the two cases show that TRACE can distinguish an overall stance from local concessions, examples, and isolated negative expressions by interpreting them through their chronological semantic relations.

\section{Analysis of Stance-Change Cases}
\label{app:stance_change}

UConStance contains 291 user-level instances with annotated stance transitions. Because this subset contains only positive stance-change cases, it supports analysis of stance evolution but does not evaluate binary detection of whether a stance change occurs. Table~\ref{tab:stance_change_results} first reports overall stance Macro-F1 under the five stance-oriented baseline settings. The large variation across input settings shows that determining a single overall label remains difficult when a user's position changes over time; moreover, gold evidence does not consistently resolve this ambiguity because evidence from different stages may support different labels.

We further use a change-aware prompt that predicts the chronologically ordered stance segments and their supporting evidence. Segment-level stance accuracy ranges from 65.29\% to 72.51\%, whereas exact recovery of the complete stance sequence ranges from only 5.50\% to 12.37\%. Segment-level evidence F1 ranges from 34.95\% to 42.80\%. Thus, LLMs can often recognize individual stance stages, but reliably recovering the complete temporal structure, including the number, order, and grounding of all stages, remains substantially more challenging. We treat these cases as an auxiliary benchmark resource rather than part of TRACE's primary task, which predicts one evidence-grounded overall stance.

\begin{table*}[t]
\centering
\small
\setlength{\tabcolsep}{4pt}
\renewcommand{\arraystretch}{0.95}

\textbf{(a) Overall stance Macro-F1}\\[2pt]
\begin{tabular}{lccccc}
\toprule
Model & Full Conv. & User Only & Gold Evi. + Conv. & Gold Evi. Only & Gold Evi. + Summ. \\
\midrule
GPT-4o-mini      & 35.30 & 29.99 & 28.41 & 31.21 & 30.97 \\
GPT-4.1          & 33.10 & 36.83 & 37.28 & 35.09 & 33.17 \\
Claude-Sonnet-4  & 29.27 & 25.22 & 29.52 & 29.94 & 28.06 \\
\midrule
Qwen2.5-7B       & 19.81 & 22.57 & 25.63 & 27.38 & 27.63 \\
Qwen2.5-14B      & 39.11 & 29.00 & 24.75 & 34.96 & 32.83 \\
Qwen3-4B         & 27.56 & 25.91 & 23.65 & 24.63 & 26.48 \\
Qwen3-8B         & 31.56 & 30.00 & 27.42 & 31.50 & 29.81 \\
\bottomrule
\end{tabular}

\vspace{6pt}
\textbf{(b) Change-aware segment prediction}\\[2pt]
\begin{tabular}{lccc}
\toprule
Model & Segment Accuracy & Sequence Exact & Segment Evidence F1 \\
\midrule
GPT-4o-mini & 72.51 & 5.50  & 42.25 \\
Qwen2.5-7B  & 65.29 & 7.56  & 38.33 \\
Qwen2.5-14B & 65.83 & 11.68 & 42.80 \\
Qwen3-4B    & 65.40 & 12.37 & 41.73 \\
Qwen3-8B    & 71.75 & 10.31 & 34.95 \\
\bottomrule
\end{tabular}
\caption{Results on the 291 stance-change instances (\%). Panel (a) reports overall stance Macro-F1 under different input settings. Panel (b) reports change-aware segment prediction.}
\label{tab:stance_change_results}
\end{table*}

\section{Class-wise Stance Results}
\label{app:classwise_results}

Table~\ref{tab:trace_classwise_f1} reports the class-wise F1 of TRACE. The dataset contains 2,451 \textit{favor}, 5,064 \textit{against}, 2,476 \textit{neutral}, and 337 \textit{irrelevant} instances. \textit{Against} obtains the strongest F1 across all models, partly reflecting its larger representation and the presence of explicit rebuttals in argumentative conversations. \textit{Favor} is moderately more difficult because support is often expressed through qualifications or defenses of a broader principle rather than direct agreement. \textit{Neutral} shows the largest model-dependent variation: Qwen2.5-14B reaches 41.32 F1, whereas the Qwen3 models frequently map mixed or qualified positions to a polarized label. Despite its limited support, \textit{irrelevant} remains distinguishable, with F1 ranging from 35.54 to 36.96. These results indicate that the remaining challenge is not confined to the minority \textit{irrelevant} class, but also involves separating genuinely neutral reasoning from implicitly polarized stance.

\begin{table}[t]
\centering
\small
\setlength{\tabcolsep}{3pt}
\renewcommand{\arraystretch}{0.95}
\begin{tabular}{lcccc}
\toprule
Model & Favor & Against & Neutral & Irrelevant \\
\midrule
Qwen2.5-7B
& 38.64
& 63.79
& \underline{29.85}
& 35.54 \\
Qwen2.5-14B
& \textbf{49.05}
& 59.42
& \textbf{41.32}
& 36.20 \\
Qwen3-4B
& 43.73
& \textbf{65.36}
& 17.59
& \underline{36.42} \\
Qwen3-8B
& \underline{46.10}
& \underline{64.27}
& 21.40
& \textbf{36.96} \\
\bottomrule
\end{tabular}
\caption{Class-wise stance F1 of TRACE (\%). Bold and underlined values denote the best and second-best results for each class.}
\label{tab:trace_classwise_f1}
\end{table}

\section{Detailed Anchor-Depth Sensitivity}
\label{app:k_sensitivity_details}

Table~\ref{tab:k_sensitivity_details} provides the exact values underlying Figure~\ref{fig:k_sensitivity}. Across \(K\in\{1,\ldots,5\}\), the average stance Macro-F1 varies by less than 0.47\%, and the largest within-model range is only 0.65\%. This confirms that TRACE's stance detection is not dependent on a narrowly tuned anchor boundary. Evidence F1 is more sensitive to \(K\): it increases sharply from \(K=1\) to \(K=2\), peaks consistently at \(K=3\), and then gradually decreases. A small \(K\) provides insufficient stable anchors, whereas a larger \(K\) directly retains more weak or redundant early utterances. We therefore use \(K=3\), which provides the strongest evidence grounding while preserving the stable stance performance observed across all settings.

\begin{table*}[t]
\centering
\small
\setlength{\tabcolsep}{6pt}
\renewcommand{\arraystretch}{0.95}
\begin{tabular}{ccccc}
\toprule
\(K\) & Qwen2.5-7B & Qwen2.5-14B & Qwen3-4B & Qwen3-8B \\
\midrule
1 & 42.31 / 60.31 & 46.18 / 60.64 & 41.42 / 60.85 & 42.32 / 60.62 \\
2 & 42.09 / 70.72 & 46.69 / 70.92 & 41.07 / 71.31 & 42.42 / 71.08 \\
3 & 41.96 / \textbf{71.64} & 46.50 / \textbf{71.78} & 40.77 / \textbf{72.00} & 42.18 / \textbf{71.89} \\
4 & 41.73 / 70.35 & 46.54 / 70.47 & 40.98 / 70.57 & 42.15 / 70.51 \\
5 & 41.84 / 68.75 & 46.52 / 68.87 & 41.00 / 68.92 & 42.17 / 68.86 \\
\bottomrule
\end{tabular}
\caption{Detailed sensitivity results for anchor depth \(K\) (\%). Each cell reports stance Macro-F1 / evidence F1.}
\label{tab:k_sensitivity_details}
\end{table*}

\section{Inference Efficiency Analysis}
\label{app:inference_efficiency}

We analyze TRACE's computational cost at both the structure-construction and model-inference stages. Token counts are approximate and are obtained from the actual formatted prompts using the common estimate of four English characters per token. They are intended to indicate computational scale rather than exact tokenizer-specific billing. Table~\ref{tab:inference_efficiency} separates the one-time tree construction shared by all evaluated models from the path scoring performed independently by each stance model.

Information extraction and relation construction require 70,998 and 43,068 calls, respectively, corresponding to approximately 81.0 million input tokens in total. These stages produce approximately 5.2 million output tokens and are executed only once; the resulting trees are reused across all model-specific experiments. Each instance contains 9.12 reasoning paths on average, yielding 94,176 path prompts per model. A path prompt contains approximately 357 tokens, compared with 15,868 tokens for a Full Conversation prompt and 1,531 tokens for a User Only prompt. TRACE therefore reduces the context length of each model-specific reasoning unit by approximately 97.7\% relative to Full Conversation, avoiding the long-context memory pressure observed when complete conversations are repeatedly processed.

The implementation obtains a stance distribution by scoring four candidate labels. Counting each candidate evaluation separately gives approximately 134.6 million processed input tokens per model, which remains 17.9\% below the approximately 163.9 million input tokens required by Full Conversation. If the shared path prefix is counted once, the unique path-prompt volume is approximately 33.7 million tokens. In contrast, User Only requires only 15.8 million input tokens and is computationally cheaper, but discards the conversational relations that TRACE uses to improve stance and evidence performance. Once path distributions have been obtained, support-anchored pruning and final stance aggregation are deterministic and require no further LLM calls.

TRACE also compresses its intermediate evidence representation. Across the four models, the initial path output contains approximately 4.21 candidate evidence utterances per instance, which pruning reduces to 2.21, a reduction of 47.6\%. Ninety percent of final evidence sets contain at most three utterances. Thus, TRACE introduces additional structured inference relative to User Only, but controls the per-call context length, amortizes tree construction across models, and converts dense path outputs into compact evidence without further model invocation.

\begin{table*}[t]
\centering
\small
\setlength{\tabcolsep}{5pt}
\renewcommand{\arraystretch}{0.95}
\begin{tabular}{lccrr}
\toprule
Stage & Scope & Calls or Units & Avg. Input Tokens & Total Input Tokens \\
\midrule
Full Conversation       & Per model & 10,328 calls & 15,868 & 163.9M \\
User Only               & Per model & 10,328 calls & 1,531  & 15.8M \\
\midrule
Information Extraction  & Shared    & 70,998 calls & 749    & 53.2M \\
Relation Construction   & Shared    & 43,068 calls & 645    & 27.8M \\
Path Scoring            & Per model & 94,176 paths & 357    & 33.7M unique / 134.6M effective \\
Pruning + Aggregation   & Per model & 0 LLM calls & -- & 0 \\
\bottomrule
\end{tabular}
\caption{Approximate inference scale on the full UConStance test set. ``Shared'' stages are executed once and reused across models. Path scoring reports both unique prompt tokens and effective tokens processed by the current four-label candidate-scoring implementation.}
\label{tab:inference_efficiency}
\end{table*}

\section{Additional Annotation Details}
\label{app:annotation}

\noindent\textbf{Annotators and Communication.} Six NLP researchers conducted human post-annotation of the GPT-4o-mini pre-annotations. They were provided with written guidelines covering target verification, stance definitions, evidence selection, stance changes, and use of the annotation interface. Multiple group meetings and ongoing discussions supported a shared understanding of the guidelines and clarification of ambiguous cases. Annotators could correct the pre-annotated labels and evidence rather than accepting the model outputs. Disagreements were discussed until consensus was reached.

\noindent\textbf{Annotation Instructions.} Annotators first checked that the normalized target faithfully represented the viewpoint in the initiating post. For each selected user, they considered the user's utterances throughout the conversation rather than judging an isolated utterance. The instructions defined \textit{favor} as supporting the target, \textit{against} as opposing it, \textit{neutral} as discussing it without a clear preference or expressing a balanced or conditional position, and \textit{irrelevant} as having no target-related stance or viewpoint throughout the conversation. A user could not be labelled \textit{irrelevant} merely because some utterances were off-topic. Evidence had to consist of a concise set of utterance identifiers belonging to that user and directly supporting the annotated stance; other participants' utterances served only as interpretive context. The guidelines prioritized users with at least two utterances. For the auxiliary stance-change annotations, annotators marked a change only when the text supported a clear transition between different stance labels, not merely a change in intensity. They then organized the relevant utterances into chronological segments with separate stance labels and evidence. Providing explanations from scratch was not required, and annotators could revise the existing explanation.

\begin{figure*}[t]
\centering
\includegraphics[width=\textwidth]{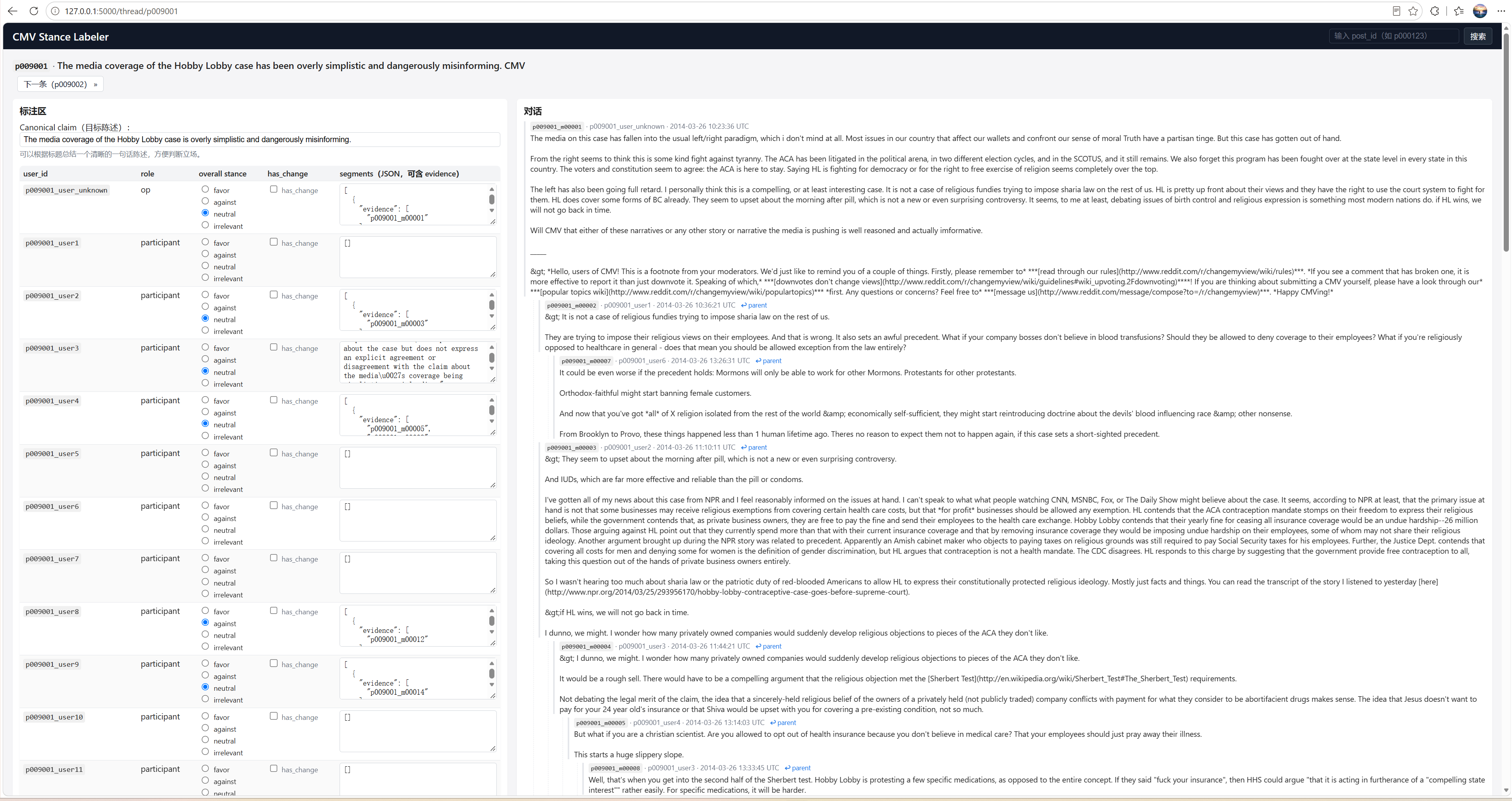}%
\caption{Web-based interface for human verification and correction of model-assisted annotations. The annotation panel supports editing the target and user-level annotations, while the conversation panel presents the full discussion with authorship and reply relations.}
\label{fig:annotation_interface}
\end{figure*}

\noindent\textbf{Annotation Interface.} Figure~\ref{fig:annotation_interface} illustrates the web-based annotation tool. The annotation panel displays the normalized target and user-level pre-annotations, allowing annotators to edit the overall stance, change indicator, and segment annotations containing evidence identifiers. The conversation panel displays the full discussion with utterance identifiers, authors, timestamps, and threaded reply relations. This side-by-side layout allows annotators to inspect the conversational context while verifying evidence authorship and correcting the annotations.

\begin{table*}[t]
\centering
\begin{tcolorbox}[
colframe=black!75!white,
colback=white,
sharp corners,
boxrule=0.8pt,
width=\textwidth,
title={Prompt for Full Conversation stance and evidence annotation}
]
\small
You are a stance detection expert.\\{}
\\{}
Task:\\{}
Given a TARGET and the full conversation history, determine the specified USER's overall stance toward the TARGET.\\{}
\\{}
Stance labels (choose exactly ONE):\\{}
- favor: the user supports the target.\\{}
- against: the user opposes the target.\\{}
- neutral: the user discusses the target but does not take a clear side.\\{}
- irrelevant: all of the user's messages are unrelated to the target and express no stance toward it. If the user meaningfully discusses the target at least once, do not choose irrelevant.\\{}
\\{}
Important rules:\\{}
1) Consider only the specified USER's utterances as stance evidence. Other speakers are context only.\\{}
2) Use the conversation history and reply relations to resolve coreference, sarcasm, negation, and quotation.\\{}
3) Do not treat a quoted or reported opinion as the USER's stance unless the USER explicitly endorses it.\\{}
4) If the USER expresses conflicting positions, determine the overall stance according to the amount, strength, and recency of the evidence; if it remains unclear, choose neutral.\\{}
5) Output valid JSON only, with no additional text.\\{}
\\{}
TARGET:\\{}
\{target\}\\{}
\\{}
USER\_ID:\\{}
\{user\_id\}\\{}
\\{}
FULL CONVERSATION:\\{}
\{conversation\}\\{}
\\{}
Output JSON schema:\\{}
\{\\{}
\quad "user\_id": "\ldots",\\{}
\quad "target": "\ldots",\\{}
\quad "label": "favor|against|neutral|irrelevant",\\{}
\quad "evidence": ["utterance\_id", "\ldots"]\\{}
\}\\{}
\\{}
If the label is not irrelevant, select one to four evidence utterance IDs from the specified USER's messages. If the label is irrelevant, return an empty evidence list.
\end{tcolorbox}
\caption{Prompt for overall-stance and evidence annotation from the full conversation. The same prompt is used for the Full Conversation baseline.}
\label{tab:prompt_annotation_full_conversation_stance_evidence}
\end{table*}

\begin{table*}[t]
\centering
\begin{tcolorbox}[
colframe=black!75!white,
colback=white,
sharp corners,
boxrule=0.8pt,
width=\textwidth,
title={Prompt for stance-change segmentation and evidence annotation}
]
\small
You are a stance detection expert.\\{}
\\{}
Task:\\{}
Given a TARGET, the full multi-party conversation, and a specified USER whose stance changes during the conversation, segment the USER's stance trajectory into a chronological sequence. Assign one stance label and supporting evidence to each segment.\\{}
\\{}
Stance labels: favor, against, neutral, irrelevant.\\{}
\\{}
Important rules:\\{}
1) Only the specified USER's utterances may be selected as evidence; other speakers provide context.\\{}
2) Use the conversation history and reply relations to resolve coreference, sarcasm, negation, and quotation.\\{}
3) Return segments in chronological order and merge adjacent segments with the same stance.\\{}
4) The final segment represents the USER's overall stance.\\{}
5) Output valid JSON only.\\{}
\\{}
TARGET:\\{}
\{target\}\\{}
\\{}
USER\_ID:\\{}
\{user\_id\}\\{}
\\{}
FULL CONVERSATION:\\{}
\{conversation\}\\{}
\\{}
Output JSON schema:\\{}
\{\\{}
\quad "user\_id": "\ldots",\\{}
\quad "target": "\ldots",\\{}
\quad "segments": [\\{}
\qquad \{"stance": "favor|against|neutral|irrelevant",\\{}
\qquad\phantom{\{} "evidence": ["utterance\_id", "\ldots"]\}\\{}
\quad ]\\{}
\}\\{}
\\{}
For each non-irrelevant segment, select one to four representative evidence utterances written by the USER. For an irrelevant segment, return an empty evidence list.
\end{tcolorbox}
\caption{Prompt for stance-change segmentation and segment-level evidence annotation.}
\label{tab:prompt_annotation_stance_change_segments}
\end{table*}

\begin{table*}[t]
\centering
\begin{tcolorbox}[
colframe=black!75!white,
colback=white,
sharp corners,
boxrule=0.8pt,
width=\textwidth,
title={Prompt for conversation summarization}
]
\small
You are a summarization assistant for stance detection.\\{}
\\{}
Task:\\{}
Given a TARGET, a specified USER\_ID, and the FULL multi-party conversation, write a concise summary of the conversation context that helps determine USER\_ID's stance toward the TARGET.\\{}
\\{}
Important rules:\\{}
1) Summarize the full conversation context, including relevant interactions between USER\_ID and other speakers.\\{}
2) Preserve information needed to interpret USER\_ID's stance, including agreement, disagreement, rebuttal, clarification, concession, sarcasm, and reply context.\\{}
3) Focus on the conversation context. Do not separately summarize the gold evidence.\\{}
4) Do not directly output the final stance label or use favor, against, neutral, or irrelevant as labels.\\{}
5) Do not add information unsupported by the conversation.\\{}
6) Keep the summary concise but specific.\\{}
\\{}
TARGET:\\{}
\{target\}\\{}
\\{}
USER\_ID:\\{}
\{user\_id\}\\{}
\\{}
FULL CONVERSATION:\\{}
\{conversation\}\\{}
\\{}
Output only the summary text:
\end{tcolorbox}
\caption{Prompt for generating the conversation summary used in the Gold Evidence + Conversation Summary setting.}
\label{tab:prompt_auxiliary_conversation_summary_generation}
\end{table*}

\begin{table*}[t]
\centering
\begin{tcolorbox}[
colframe=black!75!white,
colback=white,
sharp corners,
boxrule=0.8pt,
width=\textwidth,
title={Prompts for reference-explanation generation}
]
\small
\textbf{Overall-stance explanation}\\{}
\\{}
You are generating a short evidence-based explanation for stance detection.\\{}
\\{}
TARGET:\\{}
\{target\}\\{}
\\{}
GOLD STANCE (overall):\\{}
\{gold\_stance\}\\{}
\\{}
EVIDENCE (the user's messages, each with a message ID):\\{}
\{gold\_evidence\}\\{}
\\{}
Write ONE concise explanation. Cover the key points supported by the evidence, paraphrase rather than quoting long spans, use no bullet points, and output plain text only.\\{}
\\{}
\textbf{Stance-change explanation}\\{}
\\{}
You are generating a short evidence-based explanation for a stance-change conversation.\\{}
\\{}
TARGET:\\{}
\{target\}\\{}
\\{}
The USER's stance changes across the following chronological segments, each containing a stance label and its evidence messages:\\{}
\{gold\_stance\_segments\_and\_evidence\}\\{}
\\{}
Write ONE concise overall explanation. Explicitly describe the stance trajectory over time, briefly reflect the key evidence in each segment, paraphrase rather than quoting long spans, use no bullet points, and output plain text only.
\\{}
\\{}
\textbf{Individual stance-segment explanation}\\{}
\\{}
You are generating a short evidence-based explanation for one stance segment.\\{}
\\{}
TARGET:\\{}
\{target\}\\{}
\\{}
SEGMENT STANCE:\\{}
\{segment\_stance\}\\{}
\\{}
SEGMENT EVIDENCE (the user's messages, each with a message ID):\\{}
\{segment\_evidence\}\\{}
\\{}
Write ONE concise explanation in one or two sentences. Cover the key points supported by the evidence, paraphrase rather than quoting long spans, use no bullet points, and output plain text only.
\end{tcolorbox}
\caption{Prompts for generating reference explanations from annotated stance and evidence.}
\label{tab:prompt_annotation_reference_explanation_generation}
\end{table*}

\begin{table*}[t]
\centering
\begin{tcolorbox}[
colframe=black!75!white,
colback=white,
sharp corners,
boxrule=0.8pt,
width=\textwidth,
title={Prompt for the User Only stance-and-evidence baseline}
]
\small
You are a stance detection expert.\\{}
\\{}
Task:\\{}
Given a TARGET and all utterances written by a specified USER in a multi-turn conversation, determine the USER's overall stance toward the TARGET.\\{}
\\{}
Stance labels (choose exactly ONE):\\{}
- favor: the user supports the target.\\{}
- against: the user opposes the target.\\{}
- neutral: the user discusses the target but does not take a clear side.\\{}
- irrelevant: the user's utterances do not express a stance toward the target and are mostly unrelated to it.\\{}
\\{}
Important rules:\\{}
1) Only the USER's utterances are provided. Use only these utterances as evidence.\\{}
2) Do not assume missing context from other speakers.\\{}
3) Output valid JSON only, with no additional text.\\{}
\\{}
TARGET:\\{}
\{target\}\\{}
\\{}
USER\_ID:\\{}
\{user\_id\}\\{}
\\{}
USER UTTERANCES:\\{}
\{user\_utterances\}\\{}
\\{}
Output JSON schema:\\{}
\{\\{}
\quad "user\_id": "\ldots",\\{}
\quad "target": "\ldots",\\{}
\quad "label": "favor|against|neutral|irrelevant",\\{}
\quad "evidence": ["utterance\_id", "\ldots"]\\{}
\}\\{}
\\{}
For a non-irrelevant label, select one to four exact message IDs from the USER's utterances. For an irrelevant label, return an empty evidence list.
\end{tcolorbox}
\caption{Prompt for the User Only stance-and-evidence baseline.}
\label{tab:prompt_baseline_user_only_stance_evidence}
\end{table*}

\begin{table*}[t]
\centering
\begin{tcolorbox}[
colframe=black!75!white,
colback=white,
sharp corners,
boxrule=0.8pt,
width=\textwidth,
title={Prompt for the Gold Stance + Full Conversation baseline}
]
\small
You are a stance detection expert.\\{}
\\{}
Task:\\{}
Given a TARGET, the full conversation, a specified USER, and that USER's GOLD STANCE toward the TARGET, identify the utterance-level evidence supporting the GOLD STANCE.\\{}
\\{}
Important rules:\\{}
1) Only the specified USER's utterances are valid evidence; other speakers provide context.\\{}
2) Use conversation history and reply relations to resolve coreference, sarcasm, negation, quotation, and ambiguity.\\{}
3) The GOLD STANCE is correct. Select utterances that directly support it.\\{}
4) Do not attribute a quoted or reported opinion to the USER unless explicitly endorsed.\\{}
5) Prefer direct, explicit, and representative evidence.\\{}
6) Output valid JSON only.\\{}
\\{}
TARGET:\\{}
\{target\}\\{}
\\{}
USER\_ID:\\{}
\{user\_id\}\\{}
\\{}
GOLD STANCE:\\{}
\{gold\_stance\}\\{}
\\{}
FULL CONVERSATION:\\{}
\{conversation\}\\{}
\\{}
Output JSON schema:\\{}
\{\\{}
\quad "evidence": ["utterance\_id", "\ldots"]\\{}
\}\\{}
\\{}
Select one to four evidence IDs whenever possible, and select them only from the specified USER's messages.
\end{tcolorbox}
\caption{Prompt for the Gold Stance + Full Conversation evidence-identification baseline.}
\label{tab:prompt_baseline_gold_stance_full_conversation_to_evidence}
\end{table*}

\begin{table*}[t]
\centering
\begin{tcolorbox}[
colframe=black!75!white,
colback=white,
sharp corners,
boxrule=0.8pt,
width=\textwidth,
title={Prompt for the Gold Evidence Only baseline}
]
\small
You are an expert annotator for stance classification.\\{}
\\{}
Task:\\{}
Given a TARGET and a set of GOLD EVIDENCE utterances, determine the overall stance expressed by the evidence toward the TARGET.\\{}
\\{}
Choose exactly one label:\\{}
- favor: the evidence supports or agrees with the TARGET.\\{}
- against: the evidence opposes, criticizes, or questions the TARGET.\\{}
- neutral: the evidence discusses the TARGET without a clear supportive or opposing attitude.\\{}
- irrelevant: the evidence is not meaningfully related to the TARGET and expresses no stance toward it.\\{}
\\{}
TARGET:\\{}
\{target\}\\{}
\\{}
GOLD EVIDENCE:\\{}
\{gold\_evidence\}\\{}
\\{}
Output exactly one label from \{favor, against, neutral, irrelevant\}, with no additional words or punctuation.
\end{tcolorbox}
\caption{Prompt for the Gold Evidence Only stance-detection baseline.}
\label{tab:prompt_baseline_gold_evidence_only_to_stance}
\end{table*}

\begin{table*}[t]
\centering
\begin{tcolorbox}[
colframe=black!75!white,
colback=white,
sharp corners,
boxrule=0.8pt,
width=\textwidth,
title={Prompt for the Gold Evidence + Full Conversation baseline}
]
\small
You are an expert annotator for conversational stance classification.\\{}
\\{}
Task:\\{}
Given a TARGET, the full conversation, and GOLD EVIDENCE utterances written by a specified USER, determine the USER's overall stance toward the TARGET.\\{}
\\{}
Choose exactly one label: favor, against, neutral, or irrelevant.\\{}
\\{}
Important rules:\\{}
1) Only the specified USER's utterances constitute stance evidence; other speakers provide context.\\{}
2) Use the GOLD EVIDENCE as the primary basis for classification.\\{}
3) Do not attribute a quoted or reported opinion to the USER unless explicitly endorsed.\\{}
4) If the USER exhibits conflicting signals, rely primarily on the GOLD EVIDENCE; if the stance remains unclear, choose neutral.\\{}
5) Do not choose irrelevant if the USER meaningfully discusses the TARGET.\\{}
\\{}
TARGET:\\{}
\{target\}\\{}
\\{}
USER\_ID:\\{}
\{user\_id\}\\{}
\\{}
GOLD EVIDENCE:\\{}
\{gold\_evidence\}\\{}
\\{}
FULL CONVERSATION:\\{}
\{conversation\}\\{}
\\{}
Output exactly one label from \{favor, against, neutral, irrelevant\}, with no additional words or punctuation.
\end{tcolorbox}
\caption{Prompt for the Gold Evidence + Full Conversation stance-detection baseline.}
\label{tab:prompt_baseline_gold_evidence_full_conversation_to_stance}
\end{table*}

\begin{table*}[t]
\centering
\begin{tcolorbox}[
colframe=black!75!white,
colback=white,
sharp corners,
boxrule=0.8pt,
width=\textwidth,
title={Prompt for the Gold Evidence + Conversation Summary baseline}
]
\small
You are an expert annotator for conversational stance classification.\\{}
\\{}
Task:\\{}
Given a TARGET, a summary of the full conversation, and GOLD EVIDENCE utterances written by a specified USER, determine the USER's overall stance toward the TARGET.\\{}
\\{}
Choose exactly one label: favor, against, neutral, or irrelevant.\\{}
\\{}
Important rules:\\{}
1) Only the specified USER's utterances constitute stance evidence.\\{}
2) Use the GOLD EVIDENCE as the primary basis for classification.\\{}
3) Use the conversation summary as context for interpreting the GOLD EVIDENCE.\\{}
4) Do not attribute a quoted or reported opinion to the USER unless explicitly endorsed.\\{}
5) If conflicting signals remain unresolved, choose neutral. Do not choose irrelevant if the USER meaningfully discusses the TARGET.\\{}
\\{}
TARGET:\\{}
\{target\}\\{}
\\{}
USER\_ID:\\{}
\{user\_id\}\\{}
\\{}
GOLD EVIDENCE:\\{}
\{gold\_evidence\}\\{}
\\{}
CONVERSATION SUMMARY:\\{}
\{conversation\_summary\}\\{}
\\{}
Output exactly one label from \{favor, against, neutral, irrelevant\}, with no additional words or punctuation.
\end{tcolorbox}
\caption{Prompt for the Gold Evidence + Conversation Summary stance-detection baseline.}
\label{tab:prompt_baseline_gold_evidence_conversation_summary_to_stance}
\end{table*}

\begin{table*}[t]
\centering
\begin{tcolorbox}[
colframe=black!75!white,
colback=white,
sharp corners,
boxrule=0.8pt,
width=\textwidth,
title={Prompt for TRACE information extraction}
]
\small
You are given a TARGET and one conversation node.\\{}
\\{}
The node contains the CURRENT utterance written by the user, the parent utterance to which the CURRENT utterance replies, and child utterances written in reply to the CURRENT utterance.\\{}
\\{}
Extract the TARGET-related information expressed by the user in the CURRENT utterance. Use the CURRENT utterance as the only source of extracted information. The parent and child utterances may only clarify what the CURRENT utterance means; do not extract information expressed solely by them.\\{}
\\{}
If the CURRENT utterance contains multiple distinct pieces of TARGET-related information, output them separately, one per line. If it contains no TARGET-related information, output exactly NONE.\\{}
\\{}
TARGET:\\{}
\{target\}\\{}
\\{}
CURRENT UTTERANCE:\\{}
\{current\_utterance\}\\{}
\\{}
PARENT UTTERANCE:\\{}
\{parent\_utterance\}\\{}
\\{}
CHILD REPLIES:\\{}
\{child\_replies\}\\{}
\\{}
Output only the extracted information items, one per line, or NONE.
\end{tcolorbox}
\caption{Prompt for extracting target-related information when constructing the TRACE information-relation tree.}
\label{tab:prompt_trace_tree_information_extraction}
\end{table*}

\begin{table*}[t]
\centering
\begin{tcolorbox}[
colframe=black!75!white,
colback=white,
sharp corners,
boxrule=0.8pt,
width=\textwidth,
title={Prompt for TRACE relation identification}
]
\small
You are given a TARGET, a previous non-empty layer of TARGET-related information, and the next non-empty layer. All information items are expressed by the same user in chronological order and are represented as ``ID: information text.''\\{}
\\{}
Identify all meaningful relations describing how an information item in the current layer relates to an item in the previous layer. Output only relations that are supported by the two items. A current item may relate to multiple previous items, and multiple current items may relate to the same previous item.\\{}
\\{}
TARGET:\\{}
\{target\}\\{}
\\{}
PREVIOUS-LAYER INFORMATION:\\{}
\{previous\_layer\_information\}\\{}
\\{}
CURRENT-LAYER INFORMATION:\\{}
\{current\_layer\_information\}\\{}
\\{}
Return valid JSON only:\\{}
\{\\{}
\quad "relations": [\\{}
\qquad \{\\{}
\qquad\quad "current": "CURRENT\_INFO\_ID",\\{}
\qquad\quad "previous": "PREVIOUS\_INFO\_ID",\\{}
\qquad\quad "relation": "brief relation description"\\{}
\qquad \}\\{}
\quad ]\\{}
\}\\{}
\\{}
Use only the provided IDs. Do not output unrelated pairs or relation types such as none, unrelated, or new\_branch. If no meaningful relation exists, return \{"relations": []\}.
\end{tcolorbox}
\caption{Prompt for identifying relations between adjacent non-empty layers in the TRACE information-relation tree.}
\label{tab:prompt_trace_tree_adjacent_layer_relations}
\end{table*}

\begin{table*}[t]
\centering
\begin{tcolorbox}[
colframe=black!75!white,
colback=white,
sharp corners,
boxrule=0.8pt,
width=\textwidth,
title={Prompt for TRACE reasoning-path stance detection}
]
\small
You are given a TARGET and one reasoning path extracted from a target-related information tree. Each information item is expressed by the same user, and the path represents a local reasoning chain about the TARGET.\\{}
\\{}
Determine the stance expressed by this reasoning path toward the TARGET.\\{}
\\{}
TARGET:\\{}
\{target\}\\{}
\\{}
REASONING PATH:\\{}
\{path\_information\}\\{}
\\{}
RELATIONS WITHIN THE PATH:\\{}
\{path\_relations\}\\{}
\\{}
Choose exactly one label:\\{}
- favor: the path supports, agrees with, defends, or justifies the TARGET.\\{}
- against: the path opposes, rejects, criticizes, or challenges the TARGET.\\{}
- neutral: the path concerns the TARGET but does not clearly support or oppose it, including mixed, qualified, uncertain, or descriptive information.\\{}
- irrelevant: the path provides no useful evidence for judging the user's stance toward the TARGET.\\{}
\\{}
Return only one label from \{favor, against, neutral, irrelevant\}. The normalized likelihoods of these candidate completions are retained as the path-level stance distribution.
\end{tcolorbox}
\caption{Prompt for obtaining the stance distribution of a TRACE reasoning path.}
\label{tab:prompt_trace_reasoning_path_stance_distribution}
\end{table*}

\begin{table*}[t]
\centering
\begin{tcolorbox}[
colframe=black!75!white,
colback=white,
sharp corners,
boxrule=0.8pt,
width=\textwidth,
title={Prompt for the User Utterances explanation-generation baseline}
]
\small
You are generating a short evidence-based explanation for stance detection.\\{}
\\{}
TARGET:\\{}
\{target\}\\{}
\\{}
USER\_ID:\\{}
\{user\_id\}\\{}
\\{}
USER UTTERANCES (chronological, message ID and text):\\{}
\{user\_utterances\}\\{}
\\{}
Write ONE concise overall explanation in two to four sentences. Explain the USER's stance toward the TARGET and, if it changes, describe the trajectory over time. Reflect the key points in the USER's utterances, paraphrase rather than quoting long spans, use no bullet points, and output plain text only.
\end{tcolorbox}
\caption{Prompt for the User Utterances explanation-generation baseline.}
\label{tab:prompt_explanation_user_utterances_baseline}
\end{table*}

\begin{table*}[t]
\centering
\begin{tcolorbox}[
colframe=black!75!white,
colback=white,
sharp corners,
boxrule=0.8pt,
width=\textwidth,
title={Prompt for the Oracle Input explanation-generation baseline}
]
\small
You are generating a short evidence-based explanation for stance detection.\\{}
\\{}
TARGET:\\{}
\{target\}\\{}
\\{}
PREDICTED STANCE (overall):\\{}
\{predicted\_stance\}\\{}
\\{}
PREDICTED EVIDENCE (the user's messages, each with a message ID):\\{}
\{predicted\_evidence\}\\{}
\\{}
Write ONE concise explanation. Cover the key points supported by the evidence, paraphrase rather than quoting long spans, use no bullet points, and output plain text only.
\end{tcolorbox}
\caption{Prompt for explanation generation conditioned on the Oracle-Input baseline.}
\label{tab:prompt_explanation_oracle_input_baseline}
\end{table*}

\begin{table*}[t]
\centering
\begin{tcolorbox}[
colframe=black!75!white,
colback=white,
sharp corners,
boxrule=0.8pt,
width=\textwidth,
title={Prompt for TRACE path-grounded explanation generation}
]
\small
You are generating a short evidence-based explanation for stance detection.\\{}
\\{}
TARGET:\\{}
\{target\}\\{}
\\{}
TRACE STANCE (overall):\\{}
\{trace\_stance\}\\{}
\\{}
TRACE EVIDENCE (the user's messages, each with a message ID):\\{}
\{trace\_evidence\}\\{}
\\{}
TREE-PATH CONTEXT (the same evidence-grounded paths used to aggregate the stance):\\{}
\{evidence\_grounded\_paths\}\\{}
\\{}
Write ONE concise explanation. Cover the key points supported by the evidence, use the tree-path context only to clarify how the evidence supports the stance, paraphrase rather than quoting long spans, use no bullet points, and output plain text only.
\end{tcolorbox}
\caption{Prompt for TRACE path-grounded explanation generation.}
\label{tab:prompt_explanation_trace_evidence_grounded_paths}
\end{table*}

\end{document}